\documentclass[letterpaper]{article} %
\usepackage[preprint]{aaai2027}  %
\usepackage[hyphens]{url}  %
\usepackage{graphicx} %
\usepackage{natbib}  %
\usepackage{caption} %
\usepackage{subcaption}
\usepackage{amssymb}
\usepackage{algorithm}
\usepackage{algorithmic}

\usepackage{newfloat}
\usepackage{listings}
\DeclareCaptionStyle{ruled}{labelfont=normalfont,labelsep=colon,strut=off} %
\floatstyle{ruled}
\newfloat{listing}{tb}{lst}{}
\floatname{listing}{Listing}

\usepackage{booktabs}
\usepackage{multirow}
\usepackage{colortbl}
\newcommand{\gc}{\cellcolor{gray!20}}
\title{Measuring and Leveraging Input-Specific Attention Head Importance for Fine-Tuning Large Vision-Language Models in Medical Visual Question Answering}
\author{
    Huiseung Ryu\textsuperscript{\rm 1},
    Sion An\textsuperscript{\rm 1},
    Soopil Kim\textsuperscript{\rm 2}\corresponding,
        Sang Hyun Park\textsuperscript{\rm 1,3}\corresponding
}
\affiliations{
    \textsuperscript{\rm 1}Graduate School of Artificial Intelligence, POSTECH, Pohang, Korea\\
    \textsuperscript{\rm 2}AX Research Group for Semiconductors, DGIST, Daegu, Korea\\
    \textsuperscript{\rm 3}Department of Computer Science \& Engineering, POSTECH, Pohang, Korea\\
    huiseungryu@postech.ac.kr, soopilkim@dgist.ac.kr, sanghyunpark@postech.ac.kr
}

\begin{document}

\maketitle

\begin{abstract}
Adapting Medical Large Vision-Language Models (Med-LVLMs) to visual question answering (VQA) is challenging, as each input requires different medical knowledge depending on the imaging modality, organ, and question type.
Recent studies show that intervening on only a few attention heads can steer the model's answers in a desired direction, and that the heads important for answer generation vary across inputs. However, identifying and utilizing such heads for each input during fine-tuning remains unexplored. 
To address this gap, we propose the Head Importance Score (HIS), which directly quantifies each head's input-specific importance for answer generation, and build a fine-tuning framework upon it. 
The framework trains a lightweight Head Gate Router that predicts head importance from hidden states, using HIS as the training signal.
The trained router amplifies or suppresses the output of each head so that the heads important for answer generation contribute more strongly, guiding the Med-LVLM toward more accurate answers.
Head-intervention analyses confirm that HIS reliably identifies the heads important for answer generation, and experiments on two Med-LVLM backbones and three medical VQA benchmarks show that our method outperforms existing fine-tuning methods in most settings.
\end{abstract}

\begin{figure}[t]
\centering
\includegraphics[width=\columnwidth]{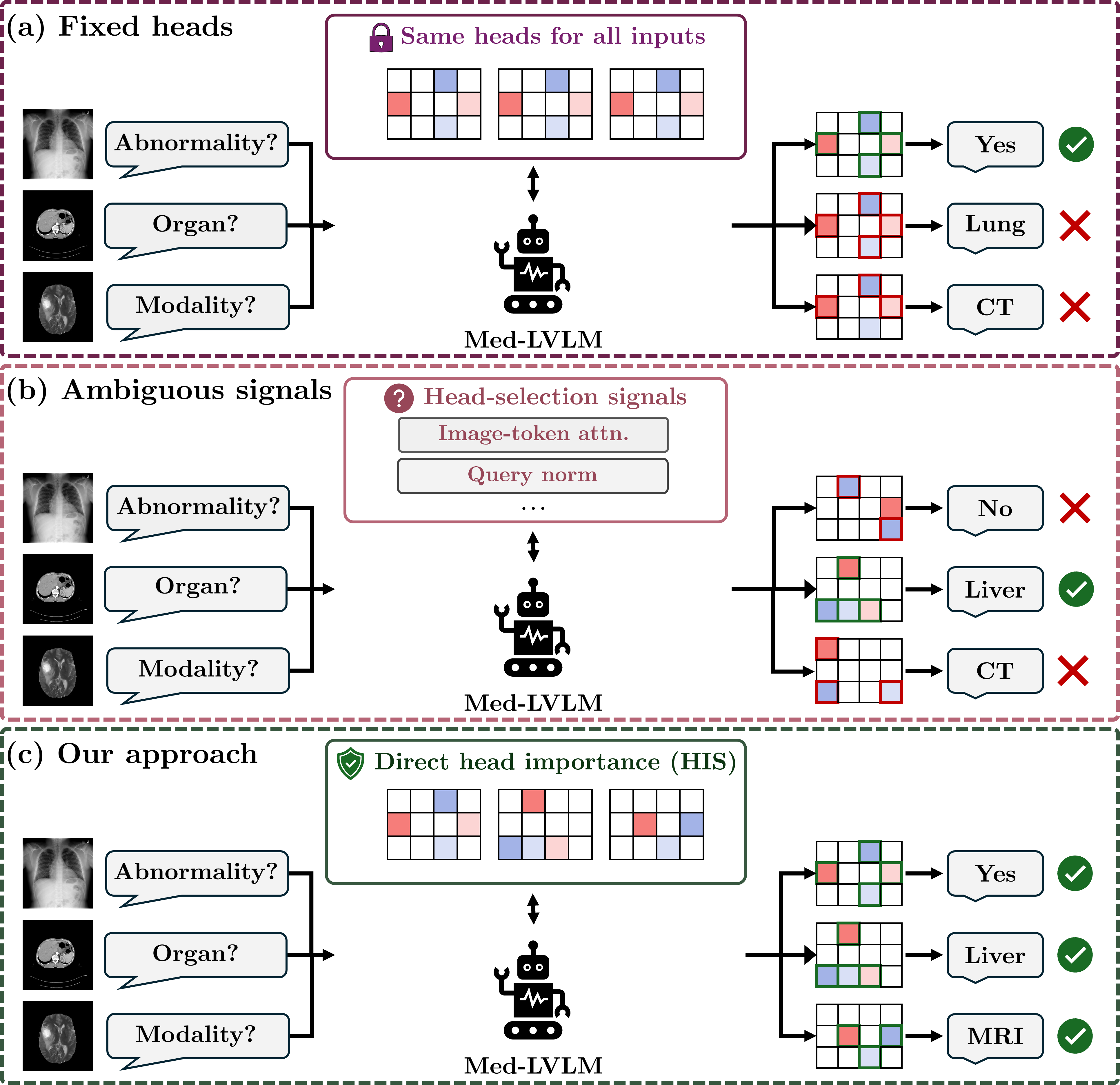}
\caption{Comparison of head-based approaches. 
Existing approaches either (a) fix the head set across all inputs or (b) rely on ambiguous signals. 
(c) Our approach guides the Med-LVLM to utilize the attention heads important for each input with supervision from HIS. 
Cell colors denote head importance on each input (red: high, blue: low), and outlined cells mark the utilized heads (green: correct, red: incorrect).}
\label{fig:teaser}
\end{figure}

\section{Introduction}
 
Large Vision-Language Models (LVLMs) have shown strong capabilities across a wide range of multimodal tasks, based on broad knowledge acquired from large-scale data. 
Fine-tuning has become the standard approach for adapting LVLMs to downstream tasks such as visual question answering (VQA) and image captioning, where they achieve strong performance. 
However, the internal mechanisms of these models are not fully understood~\cite{basile2026head, wang2025headmap}, making it challenging to fine-tune them to effectively leverage their broad knowledge for a target task~\cite{li2024mixlora, shen2024mome}.
 
Prior work on Large Language Models (LLMs) has approached this challenge at the level of attention heads.
Building on the finding that a small number of attention heads play a pivotal role in task performance~\cite{wang2025headmap, zhang2024interpreting}, these methods identify the important heads once before fine-tuning and exploit only this fixed set throughout training. 
Consequently, the same heads are shared across all inputs, making it difficult to accommodate inputs that require different functionality (Figure~\ref{fig:teaser}a).
 
This limitation is particularly problematic for medical Large Vision-Language Models (Med-LVLMs) in medical VQA, which spans different imaging modalities such as X-ray, CT, and MRI, together with a variety of organs and question types. 
Each input therefore calls for different medical knowledge. 
Recent interpretability studies on LVLMs further show that individual heads specialize in specific concepts such as colors and sentiments, and that their importance varies across inputs~\cite{basile2026head, kim2025interpreting}. 
Together, these observations make input-specific adaptation of head utilization necessary in this setting.
 
A recent routing approach accommodates such input-specific differences by activating a different subset of heads for each token~\cite{jin2025moh}. 
However, this approach selects the heads based on signals such as a router score learned through the task objective or the norm of the query vector.
These head-selection signals, which we collectively refer to as ambiguous signals, do not directly quantify the importance of each head for generating each answer token (Figure~\ref{fig:teaser}b).
Fine-tuning under such signals therefore leaves the model reliant on head utilization that is not grounded in answer generation, making it difficult for the model to leverage the knowledge each input requires.
Taken together, how to fine-tune a Med-LVLM to identify and utilize such heads remains insufficiently addressed.
 
To tackle this problem, we propose \textbf{HE}ad \textbf{I}mportance \textbf{R}outing (HEIR), a novel fine-tuning method that guides a Med-LVLM to utilize the heads important for generating each answer token.
Unlike the ambiguous signals of prior methods, we define the Head Importance Score (HIS), which maps each head's output to the vocabulary space and directly measures the deviation of the resulting value at the answer token from the head's average behavior in the pre-trained model (Figure~\ref{fig:teaser}c).
Since HIS requires access to the answer token and thus cannot be computed at inference time, we introduce a lightweight Head Gate Router into the Med-LVLM.
We train the router using the HIS computed at each training step from the current model as the training signal, so that its training target remains consistent with the model as it is updated during fine-tuning.
At inference time, the trained router strengthens the contribution of the heads important for generating each answer token, thereby guiding the Med-LVLM toward more accurate answers. 
 
Our contributions are summarized as follows:
\begin{itemize}
    \item We propose the Head Importance Score, which directly measures, at each answer-token position, the importance of each attention head for answer generation. Unlike existing ambiguous signals, HIS directly evaluates how the output of each head relates to the target answer, capturing the head importance specific to each input.
    \item We propose HEIR, a fine-tuning method that adopts HIS as a training signal. It trains a router to predict head importance at each answer-token position from the hidden states of the Med-LVLM, so that the heads important for answer generation contribute more strongly during fine-tuning.
    \item We validate the proposed method across two Med-LVLM backbones and three Medical VQA benchmarks, demonstrating the effectiveness of HIS-supervised head utilization and outperforming strong baselines in most evaluation settings.
\end{itemize}
\section{Related Work}
\subsubsection{Enhancing Med-LVLMs}

To improve the performance of Med-LVLMs, training-free methods proposed to mitigate hallucination can be applied. 
These methods intervene at inference time to suppress answers that deviate from the visual evidence in the input image.
Specifically, some methods calibrate the generative distribution by contrasting it with the outputs obtained from distorted or removed visual inputs or from earlier layers \cite{leng2024mitigating, favero2024multi, chuang2024dola}. 
Others penalize over-trust in particular tokens during decoding \cite{huang2024opera} or adjust the attention allocated to image tokens \cite{liu2024paying, woo2025dont, gong2024damro}. 
However, these inference-time interventions leave the model itself unchanged and thus cannot adapt it to the downstream medical task. 
Therefore, fine-tuning methods for Med-LVLMs have been proposed to make their responses on downstream medical tasks more faithful to the visual evidence in the input image. 
These methods refine the visual focus toward question-relevant regions or transfer multimodal alignment knowledge from medical expert CLIP models, improving both performance and visual grounding \cite{chang2025focus, chang2026enhancing}. 
Despite this progress, how to identify and utilize the attention heads important for answer generation remains underexplored.

\begin{figure*}[t]
    \centering
    \includegraphics[width=\textwidth]{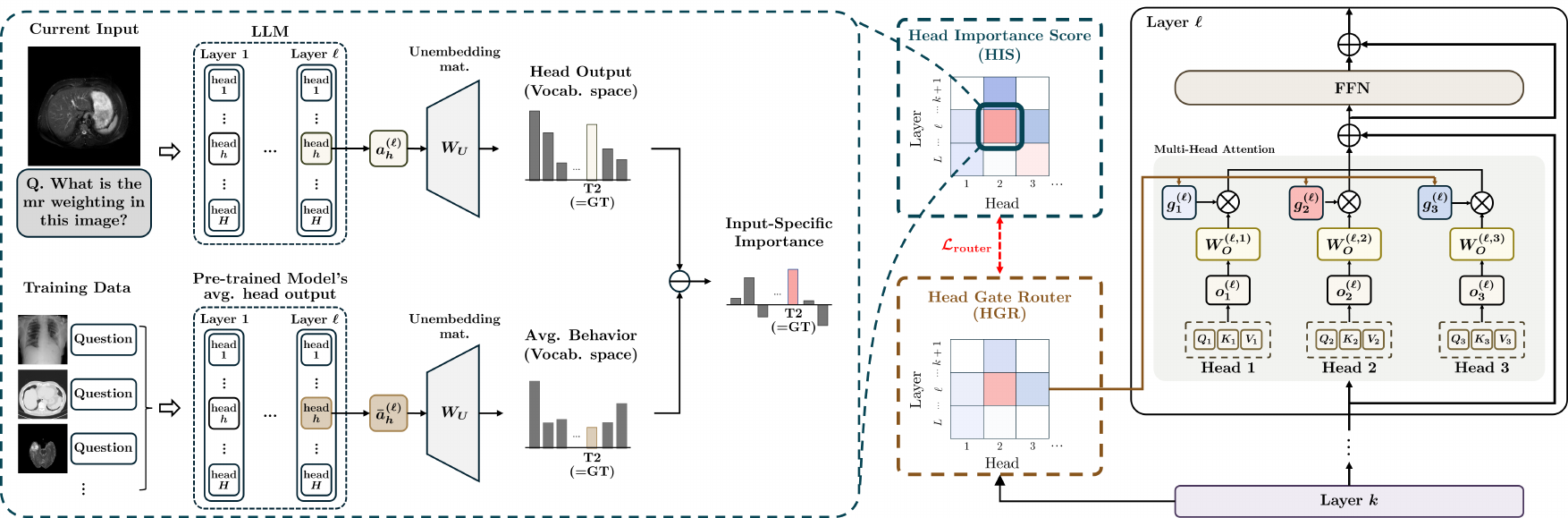}
    \caption{Overview of the proposed method. 
    \textbf{Left:} computation of the Head Importance Score (HIS).
    \textbf{Right:} the Head Gate Router (HGR), which predicts HIS from the layer-$k$ hidden state and applies a continuous gate to the output of each head.}
\label{fig:main}  
\end{figure*}

\subsubsection{Attention Head Analysis and Intervention}

Studies analyzing the internal mechanisms of LLMs have shown that a small number of attention heads play a central role when the model performs a given task, and that different heads serve different functions \cite{vig2020investigating, wang2022interpretability, todd2024function, han2025heads}. 
Building on these findings, methods have been proposed to locate and exploit the important heads. 
One line of work selectively trains only the parameters of the heads important for a task, achieving performance comparable to full fine-tuning while preserving performance on other tasks \cite{zhang2024interpreting}.
Another locates the important heads by measuring how the loss changes when a head is removed, and amplifies their influence with a lightweight layer that maps their outputs into the hidden state \cite{wang2025headmap}.
Whereas these methods fix the head set at the task level, a routing approach that activates a different subset of heads for each token was proposed to reduce the redundancy among heads \cite{jin2025moh}.
By selecting the subset with a router learned with the task objective or with the norm of each head's query vector, this approach maintains or even improves performance while activating only part of the heads.
Beyond LLMs, recent studies extend the analysis of attention heads to LVLMs. 
One study decomposes each head's output into directions in the vocabulary space and shows that individual heads align with particular semantic attributes, and that intervening on only a few of them suppresses or enhances the corresponding content \cite{basile2026head}. 
Another shows that the heads carrying information from the image to the text vary with the semantic content of the input image \cite{kim2025interpreting}. 
A recent inference-time method selectively suppresses the heads with low attention to image tokens for each query token, making the model rely more on the context provided by the visual input \cite{sarkar2025mitigating}.
However, the attention allocated to image tokens and the norm of the query vector indicate only what a head attends to or how strongly it is activated.
The router score, in turn, is learned with the task objective which evaluates the overall prediction of the model rather than measuring the output of each head.
All of them are thus ambiguous signals, as none of them directly quantifies the importance of each head for generating each answer token.
Despite such input-dependent roles of attention heads, measuring which heads matter for answer generation on each input and exploiting them during fine-tuning remains unexplored.
\section{Method}

\subsubsection{Overview}

A Med-LVLM takes an image $v$ and a question $q$ as input and autoregressively generates an answer sequence.
A vision encoder and a projection layer transform the image into visual embeddings, which are concatenated with the question embeddings and processed by an LLM decoder.

Existing methods fine-tune this model without measuring which attention heads of the LLM decoder are important for generating the answer for each input.
To address this, we propose HEIR, a fine-tuning method that encourages the model to utilize the attention heads important for generating each answer token.
Specifically, we define the Head Importance Score (HIS), which directly measures the deviation of the value that each head's output assigns to the answer token from its average behavior in the pre-trained model.
To incorporate this quantified importance into fine-tuning, we introduce the Head Gate Router, a lightweight router that learns to predict HIS from the hidden states of the Med-LVLM and modulates each head's output with a continuous gate.
At each answer-token position, the resulting gates amplify heads with high predicted importance and suppress those with low predicted importance.
The overall architecture is shown in Figure~\ref{fig:main}.

\begin{figure}[t]
\centering
\begin{subfigure}{0.49\columnwidth}
    \centering
    \includegraphics[width=\linewidth]{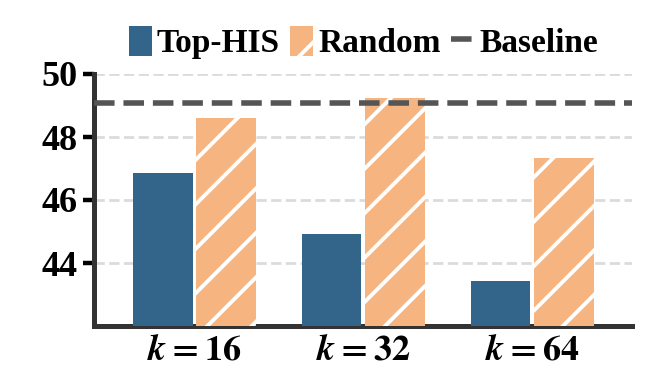}
    \caption{Open-ended}
    \label{fig:his_validity_open}
\end{subfigure}
\hfill
\begin{subfigure}{0.49\columnwidth}
    \centering
    \includegraphics[width=\linewidth]{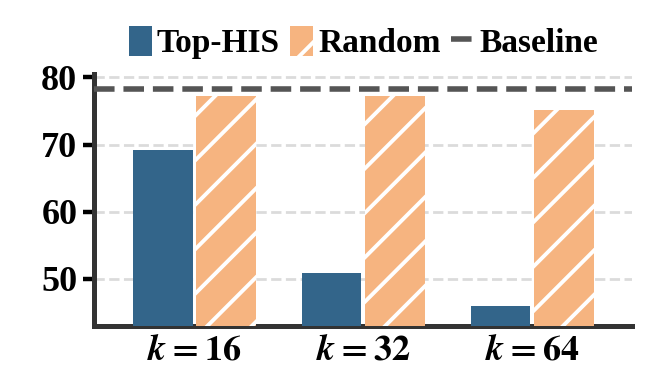}
    \caption{Close-ended}
    \label{fig:his_validity_close}
\end{subfigure}
\caption{Head-removal experiment validating HIS on (a) open-ended and (b) close-ended questions with the pre-trained HuatuoGPT-Vision-7B on the SLAKE validation set. 
Dashed lines denote the performance without intervention.}
\label{fig:his_validity}
\end{figure}
\subsubsection{Head Importance Score}

To selectively utilize the heads important for generating each answer token, we define the Head Importance Score, which directly quantifies their relative importance at each answer-token position.
 
Consider an $L$-layer LLM decoder with $H$ attention heads per layer and hidden dimension $d$.
Each head has dimension $d_h = d/H$, and the multi-head attention output at each layer decomposes into the sum of the residual stream contributions of individual heads. 
The residual stream contribution of head $h \in \{1,\ldots,H\}$ in layer $\ell \in \{1,\ldots,L\}$ at a given token position is $a_h^{(\ell)} = o_h^{(\ell)} W_O^{(\ell,h)} \in \mathbb{R}^{d}$, where $o_h^{(\ell)} \in \mathbb{R}^{d_h}$ is the attention output of head $h$ and $W_O^{(\ell,h)} \in \mathbb{R}^{d_h \times d}$ denotes the rows of the output projection $W_O^{(\ell)}$ corresponding to head $h$.
 
We quantify the importance of each head through the unembedding matrix, by measuring the deviation of the value that its residual stream contribution assigns to the answer token from its average behavior in the pre-trained model.
Each row of the unembedding matrix $W_U \in \mathbb{R}^{|\mathcal{V}| \times d}$ corresponds to a token of the vocabulary $\mathcal{V}$, and the LLM decoder applies $W_U$ to its final hidden state to obtain the logits for predicting the next token.
Since the residual stream contribution of each head has the same dimension $d$, $W_U$ can also be applied to map this contribution to the vocabulary space~\cite{nostalgebraist2020logitlens, basile2026head}.
However, part of this value comes from the average behavior of each head, the component it produces regardless of the input.
To isolate the component that arises in response to the given input, we precompute the average residual stream contribution $\bar{a}_h^{(\ell)}$ of each head in the pre-trained model on the training data, and subtract it from $a_h^{(\ell)}$.
Denoting by $u_y \in \mathbb{R}^{d}$ the row of $W_U$ corresponding to the answer token $y$ to be predicted at the given position, we compute the value that this component assigns to the answer token as $c_h^{(\ell)} = ( a_h^{(\ell)} - \bar{a}_h^{(\ell)} ) \cdot u_y$.
 
To compare the relative importance across heads, we standardize the scores over all heads at the same token position and define the HIS as
\begin{equation}
    \hat{c}_h^{(\ell)} = \frac{c_h^{(\ell)} - \mu_c}{\sigma_c},
    \label{eq:his}
\end{equation}
where $\mu_c$ and $\sigma_c$ are the mean and standard deviation of $c_h^{(\ell)}$ computed over all heads at the same position.

We verify that HIS actually identifies the heads important for answer generation through an oracle head-intervention experiment on the SLAKE validation set with the pre-trained HuatuoGPT-Vision-7B, as shown in Figure~\ref{fig:his_validity}.
All heads are ranked by HIS during generation, and the top-$k$ heads are removed by setting their residual stream contributions to zero.
This removal degrades both open-ended and close-ended performance far more than removing the same number of random heads at every $k$, and the degradation grows as $k$ increases.
These results show that the heads rated highly by HIS are indeed essential for answer generation.
 
\subsubsection{Head Gate Router}

To incorporate the head identification provided by HIS into fine-tuning, we introduce the Head Gate Router (HGR), a lightweight router that learns to predict HIS from the hidden states of the Med-LVLM and is trained jointly during fine-tuning. 
The trained router estimates HIS at each answer-token position without access to the answer, and its output is applied to the residual stream contribution of each head as a continuous gate.
 
We use the hidden state of an intermediate layer $k$ as the router input, as it jointly encodes the image and the question. 
At each answer-token position, the router maps the layer-$k$ hidden state $\mathbf{x}^{(k)} \in \mathbb{R}^{d}$ to a router score for every head in the subsequent layers, i.e., the routed heads $(\ell,h)$ with $\ell \in \{k+1,\ldots,L\}$:
\begin{equation}
    r_h^{(\ell)}
    =
    \big[ W_r \mathbf{x}^{(k)} + \mathbf{b}_r \big]_{(\ell-k-1)H+h}
    \label{eq:router}
\end{equation}
where
$W_r \in \mathbb{R}^{(L-k)H \times d}$
and
$\mathbf{b}_r \in \mathbb{R}^{(L-k)H}$.
The router input is detached from the backbone, so that gradients through the router do not propagate back into the backbone.
 
To train the router to predict HIS, we define a loss that matches the router scores standardized as in Eq.~(\ref{eq:his}), denoted $\hat{r}_h^{(\ell)}$, to the HIS at the same answer-token position.
The HIS-supervised router loss is
\begin{equation}
    \mathcal{L}_{\mathrm{router}} =
    \frac{1}{Z}
    \sum_{t \in \mathcal{T}}
    \sum_{\ell,\,h}
    \big( \hat{r}_{h,t}^{(\ell)}
        - \mathrm{sg}\big[ \hat{c}_{h,t}^{(\ell)} \big] \big)^2,
    \label{eq:loss_router}
\end{equation}
where $Z = |\mathcal{T}|\,(L-k)H$ is the normalization constant, $\mathcal{T}$ denotes the set of answer-token positions, $\mathrm{sg}[\cdot]$ denotes the stop-gradient operation, and both $\hat{r}_{h,t}^{(\ell)}$ and the target HIS $\hat{c}_{h,t}^{(\ell)}$ are computed over the routed heads.
The target HIS is recomputed at every training step from the current model and thus remains consistent with the backbone during fine-tuning, while the stop-gradient keeps this loss from updating the backbone, so that only the router is trained.

To make the model rely more strongly on the heads important for generating each answer token, we transform the relative importance estimated by the router into a continuous gate through a sigmoid and multiply it to the residual stream contribution of each head.
However, since $\mathcal{L}_{\mathrm{router}}$ matches only the standardized scores and leaves the magnitude of the router scores unconstrained, a small magnitude makes the sigmoid outputs fall into a narrow range, and every routed head receives nearly the same gate regardless of the estimated importance.
We therefore introduce a learnable scale $s > 0$ and use $s\, r_h^{(\ell)}$ as the gate input to adjust this magnitude.
The gate is computed as $g_h^{(\ell)} = 2\,\mathrm{sigmoid}(s\, r_h^{(\ell)})$ and applied to the residual stream contribution $a_h^{(\ell)}$ of each routed head as $\tilde{a}_h^{(\ell)} = g_h^{(\ell)}\, a_h^{(\ell)}$, only at the answer-token positions.

We train the scale $s$ by matching the standard deviation of the gate input to a target value $\sigma^{*}$.
Let $\sigma_{r,t}$ denote the standard deviation of the router scores over the routed heads at position $t$, and let $\bar{\sigma}_r = \frac{1}{|\mathcal{T}|} \sum_{t \in \mathcal{T}} \sigma_{r,t}$ be its average over the answer-token positions. We define
\begin{equation}
    \mathcal{L}_{\mathrm{scale}} =
    \Big( \log\big(s\, \mathrm{sg}[\bar{\sigma}_r]\big)
        - \log \sigma^{*} \Big)^2.
    \label{eq:loss_scale}
\end{equation}
Since $s\, \bar{\sigma}_r$ is a positive scalar, we measure the error in log space, which penalizes over- and under-scaling symmetrically and stabilizes the learning of $s$ regardless of the magnitude of $\bar{\sigma}_r$. 
As the stop-gradient blocks the gradient through $\bar{\sigma}_r$, this loss trains only the scale $s$. 
Through these two losses, $\mathcal{L}_{\mathrm{router}}$ learns the relative importance among heads and $\mathcal{L}_{\mathrm{scale}}$ controls the magnitude of the gate input.
As a result, the gate takes continuous values in $(0,\ 2)$ and increases with the router score, suppressing the residual stream contribution of a head with low estimated importance and amplifying that of a head with high estimated importance.
 
\subsubsection{Training Strategy and Objective of HEIR}
 
HEIR fine-tunes a pre-trained Med-LVLM on downstream medical VQA tasks with LoRA~\cite{hu2022lora}, incorporating the Head Gate Router defined above into this process.
The pre-trained weights are frozen, and only the LoRA parameters, the router, and the scale $s$ are trained.
The model is optimized with the standard language modeling loss $\mathcal{L}_{\mathrm{LLM}} = -\sum\nolimits_{t \in \mathcal{T}} \log p\big(y_t \mid v, q, y_{<t}\big)$, combined with the two router losses defined above.
 
When the router is incorporated into fine-tuning, the target HIS changes as the backbone adapts to the task, and an unstable router early in training can perturb the backbone through the gate.
To mitigate this, we divide training into three stages. 
In the \emph{adaptation} stage, both the gate and the router losses are disabled, and only the LoRA parameters are trained with $\mathcal{L}_{\mathrm{LLM}}$ so that the backbone first adapts to the task. 
In the \emph{router alignment} stage, the router loss is enabled while the gate remains disabled, training the router to match HIS before the gate intervenes in the backbone. 
In the \emph{joint} stage, the gate is enabled and all losses are used, so that the router is trained jointly with the backbone through the gate.
 
\begin{table*}[t]
\centering
\small
\setlength{\tabcolsep}{14pt}
\begin{tabular}{c|l|cc|cc|cc}
\toprule
\multirow{2}{*}{Med-LVLM} & \multirow{2}{*}{Method}
& \multicolumn{2}{c|}{SLAKE} & \multicolumn{2}{c|}{VQA-RAD} & \multicolumn{2}{c}{PathVQA} \\
\cmidrule(lr){3-4} \cmidrule(lr){5-6} \cmidrule(lr){7-8}
& & Open & Close & Open & Close & Open & Close \\
\midrule
\multirow{14}{*}{\shortstack{HuatuoGPT-Vision\\+ LoRA}}
 & Greedy   & 85.91 & 91.55 & 37.45 & 74.41 & 39.32 & 93.81 \\
 & VCD      & 85.76 & 90.99 & 34.82 & 75.59 & 36.28 & 93.72 \\
 & DoLa     & 85.93 & 90.99 & 35.23 & 75.59 & 37.58 & 93.22 \\
 & OPERA    & 86.57 & 91.55 & 37.48 & 74.02 & \textbf{40.02} & 93.84 \\
 & AVISC    & 85.54 & 91.83 & 35.44 & 75.20 & 37.53 & 93.57 \\
 & M3ID     & 86.29 & 90.99 & 38.18 & 75.98 & 37.64 & 93.90 \\
 & DAMRO    & 85.87 & 91.55 & 39.24 & 75.59 & 37.43 & 94.10 \\
 & PAI      & 85.90 & 91.27 & 36.06 & 75.20 & 38.36 & 93.78 \\
 & SPIN     & 86.19 & 91.83 & 37.96 & 75.20 & 39.08 & 93.90 \\
 & MoH      & 85.85 & 89.58 & 36.73 & 75.98 & 38.53 & 93.36 \\
 & HeadMap  & 84.25 & 91.27 & 35.52 & 75.20 & 39.07 & 93.39 \\
 & A3Tune   & 86.59 & 90.42 & 39.56 & 74.02 & 38.70 & 93.66 \\
 & MedAlign & 86.27 & 92.11 & 39.68 & 72.83 & 39.16 & 93.78 \\
 & \gc HEIR & \gc\textbf{87.14} & \gc\textbf{92.39} & \gc\textbf{40.99} & \gc\textbf{76.38} & \gc 39.26 & \gc\textbf{94.37} \\
\midrule
\multirow{14}{*}{\shortstack{LLaVA-Med-1.5\\+ LoRA}}
 & Greedy   & 83.29 & 89.30 & 31.91 & 69.29 & 38.79 & 92.54 \\
 & VCD      & 83.50 & 88.45 & 32.57 & 70.47 & 37.49 & 92.07 \\
 & DoLa     & 83.44 & 89.30 & 31.91 & 69.29 & \textbf{38.87} & 92.54 \\
 & OPERA    & 83.07 & 89.30 & 31.80 & 69.29 & 38.76 & 92.54 \\
 & AVISC    & 82.78 & 87.04 & 34.17 & 69.68 & 36.93 & 92.75 \\
 & M3ID     & 83.20 & 88.45 & 34.62 & 69.29 & 37.43 & 92.13 \\
 & DAMRO    & 81.65 & 88.73 & 32.52 & 69.29 & 35.27 & 91.95 \\
 & PAI      & 82.88 & 88.73 & 32.01 & 70.87 & 38.51 & 92.66 \\
 & SPIN     & 83.57 & 89.30 & 32.86 & 70.47 & 38.65 & 92.57 \\
 & MoH      & 82.03 & 87.89 & 34.91 & 71.26 & 37.77 & 92.22 \\
 & HeadMap  & 79.07 & 84.79 & 31.53 & 62.20 & 26.46 & 82.57 \\
 & A3Tune   & 82.21 & 87.89 & 35.55 & 70.87 & 38.68 & 92.57 \\
 & MedAlign & 82.65 & 88.73 & 33.91 & 70.08 & 37.79 & 92.54 \\
 & \gc HEIR & \gc\textbf{83.81} & \gc\textbf{89.86} & \gc\textbf{37.15} & \gc\textbf{72.05} & \gc 38.22 & \gc\textbf{93.25} \\
\bottomrule
\end{tabular}
\caption{Performance on medical VQA benchmarks using HuatuoGPT-Vision-7B and LLaVA-Med-1.5.}
\label{tab:main}
\end{table*}
The overall training objective is the sum of the language modeling loss and the two router losses:
\begin{equation}
    \mathcal{L} = \mathcal{L}_{\mathrm{LLM}}
    + \lambda_{\mathrm{router}}\, \mathcal{L}_{\mathrm{router}}
    + \lambda_{\mathrm{scale}}\, \mathcal{L}_{\mathrm{scale}},
    \label{eq:total_loss}
\end{equation}
where $\lambda_{\mathrm{router}}$ and $\lambda_{\mathrm{scale}}$ weight $\mathcal{L}_{\mathrm{router}}$ and $\mathcal{L}_{\mathrm{scale}}$, respectively.
\section{Experiments}

\paragraph{Med-LVLMs.}
We use two representative Med-LVLM backbones, LLaVA-Med-1.5~\cite{li2023llava} and HuatuoGPT-Vision-7B~\cite{chen2024towards}, and adopt greedy decoding as the default. 
We fine-tune both models on each downstream dataset with LoRA~\cite{hu2022lora}.

\paragraph{Datasets.}
We use three medical VQA benchmarks, SLAKE~\cite{liu2021slake}, VQA-RAD~\cite{lau2018dataset}, and PathVQA~\cite{he2020pathvqa}, all of which contain both open-ended and close-ended questions.

\paragraph{Baselines.}
As fine-tuning baselines, we compare standard LoRA fine-tuning, A3Tune~\cite{chang2025focus}, MedAlign~\cite{chang2026enhancing}, MoH~\cite{jin2025moh}, and HeadMap~\cite{wang2025headmap}. 
For MoH, we apply its parameter-free continue-tuning variant during LoRA fine-tuning, and for HeadMap, we apply it to the LLM decoder of each Med-LVLM.
We also compare training-free baselines, all applied to the models obtained by standard LoRA fine-tuning. 
We include methods proposed to mitigate hallucination, VCD~\cite{leng2024mitigating}, DoLa~\cite{chuang2024dola}, OPERA~\cite{huang2024opera}, AVISC~\cite{woo2025dont}, M3ID~\cite{favero2024multi}, DAMRO~\cite{gong2024damro}, PAI~\cite{liu2024paying}, and SPIN~\cite{sarkar2025mitigating}.
We take the LoRA-tuned model with greedy decoding as the base reference.

\paragraph{Metrics.}
As metrics, we adopt Recall on open-ended questions and Accuracy on close-ended questions, as in LLaVA-Med~\cite{li2023llava}.

\paragraph{Effectiveness of HIS-Supervised Fine-Tuning.}
Table~\ref{tab:main} reports the Medical VQA results on the two Med-LVLM backbones. 
HEIR achieves the best performance in most settings.
On SLAKE and VQA-RAD, it achieves the best performance for both question types on both backbones, with gains of 1.31 on HuatuoGPT-Vision and 1.60 on LLaVA-Med-1.5 over the strongest baselines on the open-ended questions of VQA-RAD. 
On PathVQA, it remains competitive with the strongest baselines on the open-ended questions while achieving the best close-ended performance for both backbones.
We attribute the remaining gap on the open-ended questions to the composition of PathVQA, where the images are limited to pathology and the questions derived from captions concentrate on a few forms while the open-ended answers vary widely.
Similar inputs are thus paired with conflicting head importance targets derived from the different answers, which makes it challenging for the router to fit these targets from the input alone.
Among the fine-tuning baselines, exploiting a fixed head set (HeadMap) falls below standard LoRA fine-tuning in nearly all settings, and selecting heads based on ambiguous signals (MoH) yields no consistent improvement.
These results show that the router supervised by HIS guides the Med-LVLM to effectively utilize the heads important for each input.

\begin{figure}[t]
\centering
\begin{subfigure}{0.49\columnwidth}
    \centering
    \includegraphics[width=\linewidth]{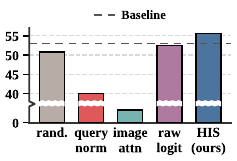}
    \caption{Open-ended}
    \label{fig:intervention_open}
\end{subfigure}
\hfill
\begin{subfigure}{0.49\columnwidth}
    \centering
    \includegraphics[width=\linewidth]{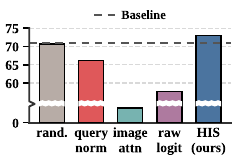}
    \caption{Close-ended}
    \label{fig:intervention_close}
\end{subfigure}
\caption{Comparison of head-selection signals on (a) open-ended and (b) close-ended questions with the pre-trained HuatuoGPT-Vision-7B on SLAKE. 
Dashed lines denote the performance without intervention.}
\label{fig:intervention_b}
\end{figure}
\begin{table}[t]
\centering
\setlength{\tabcolsep}{5pt}
\begin{tabular}{l|cc|cc}
\toprule
 & \multicolumn{2}{c|}{Pearson $r$} & \multicolumn{2}{c}{Spearman $\rho$} \\
\cmidrule(lr){2-3} \cmidrule(lr){4-5}
 & Open & Close & Open & Close \\
\midrule
Query-norm (MoH)       & 0.08 & 0.12 & 0.05 & 0.11 \\
Image-attention (SPIN) & 0.06 & 0.06 & 0.05 & 0.02 \\
HEIR                   & \textbf{0.72} & \textbf{0.82} & \textbf{0.51} & \textbf{0.68} \\
\bottomrule
\end{tabular}
\caption{Correlation between the per-head scores of each method and HIS with HuatuoGPT-Vision-7B on SLAKE (mean over samples).}
\label{tab:router_prediction_analysis}
\end{table}
\begin{table}[t]
\centering
\begin{tabular}{ccc|cc}
\toprule
$\mathcal{L}_{\mathrm{LLM}}$ & $\mathcal{L}_{\mathrm{router}}$ & $\mathcal{L}_{\mathrm{scale}}$ & Open & Close \\
\midrule
\checkmark &            &            & 86.20 & 91.55 \\
\checkmark & \checkmark &            & 86.81 & 91.27 \\
\checkmark &            & \checkmark & 85.71 & 91.55 \\
\checkmark & \checkmark & \checkmark & \textbf{87.14} & \textbf{92.39} \\
\bottomrule
\end{tabular}
\caption{Ablation study on the training objective with HuatuoGPT-Vision-7B on SLAKE.}
\label{tab:ablation_loss}
\end{table}
\paragraph{Effectiveness of the Head Importance Score.}
To verify that HIS identifies the attention heads important for answer generation better than ambiguous signals, we compare them through a head-intervention experiment.
Here, HIS is used as an oracle score computed with access to the answer token. 
The experiment is conducted with the pre-trained HuatuoGPT-Vision-7B on SLAKE, where all heads are ranked by each signal during generation.
Under an identical intervention protocol that amplifies the outputs of the top-$k$ heads by $\times 2$ and suppresses the bottom-$k$ heads by $\times 0$, HIS is the only signal that improves both open-ended and close-ended performance over the baseline, which denotes the performance of the pre-trained model without intervention, with gains of $+2.56$ and $+1.97$, respectively (Figure~\ref{fig:intervention_b}). 
Ambiguous signals such as the query norm and attention to the image fall below the baseline on both metrics, indicating that the intervention guided by these signals performs worse than no intervention at all.
The raw logit, which measures the value that each head's output assigns to the answer token without subtracting its average behavior in the pre-trained model, falls below the baseline on open-ended performance and suffers a large drop on close-ended performance.
These results highlight the importance of subtracting each head's average behavior when measuring its input-specific importance.
These results support that HIS reliably identifies the heads important for answer generation.

\paragraph{Router Prediction Analysis.}
We evaluate the trained router to verify whether it reproduces HIS at inference time, and compare it with the ambiguous signals of prior methods, the query norm (MoH) and the attention to the image (SPIN). 
As metrics, we adopt the Pearson correlation for value-level agreement and the Spearman correlation for rank agreement across heads. 
For each sample in SLAKE, we measure the correlation between the per-head scores of each method and the HIS over the routed heads at every answer-token position, and average the correlations over the positions.
As shown in Table~\ref{tab:router_prediction_analysis}, the router predictions of HEIR exhibit moderate to strong correlations with HIS across both metrics and question types.
The ambiguous signals, in contrast, do not exceed 0.12 on any metric or question type.
These results confirm that the trained router captures both the variation and the ordering of HIS, which the ambiguous signals fail to reflect.

\paragraph{Ablation Study on the Training Objective.}
Eq.~(\ref{eq:total_loss}) contains two router loss terms, $\mathcal{L}_{\mathrm{router}}$ and $\mathcal{L}_{\mathrm{scale}}$. 
To examine their effect, we compare training with both terms against the variants that remove either or both, with the gate applied in all variants. 
As shown in Table~\ref{tab:ablation_loss}, the variant trained with $\mathcal{L}_{\mathrm{LLM}}$ alone performs similarly to standard LoRA fine-tuning, showing that the router fails to identify the important heads without supervision from HIS.
Adding $\mathcal{L}_{\mathrm{router}}$ improves open-ended performance but slightly decreases close-ended accuracy, suggesting that without $\mathcal{L}_{\mathrm{scale}}$, the relative importance learned from HIS may not be sufficiently reflected in the resulting gate values.
In contrast, adding $\mathcal{L}_{\mathrm{scale}}$ alone degrades the open-ended performance, since it enlarges the gate input while the router still fails to identify the important heads. 
Combining both terms yields the best performance on both question types, showing that HIS supervision leads to consistent gains only when the gate magnitude is also controlled.

\begin{figure*}[t]
\centering
\includegraphics[width=\textwidth]{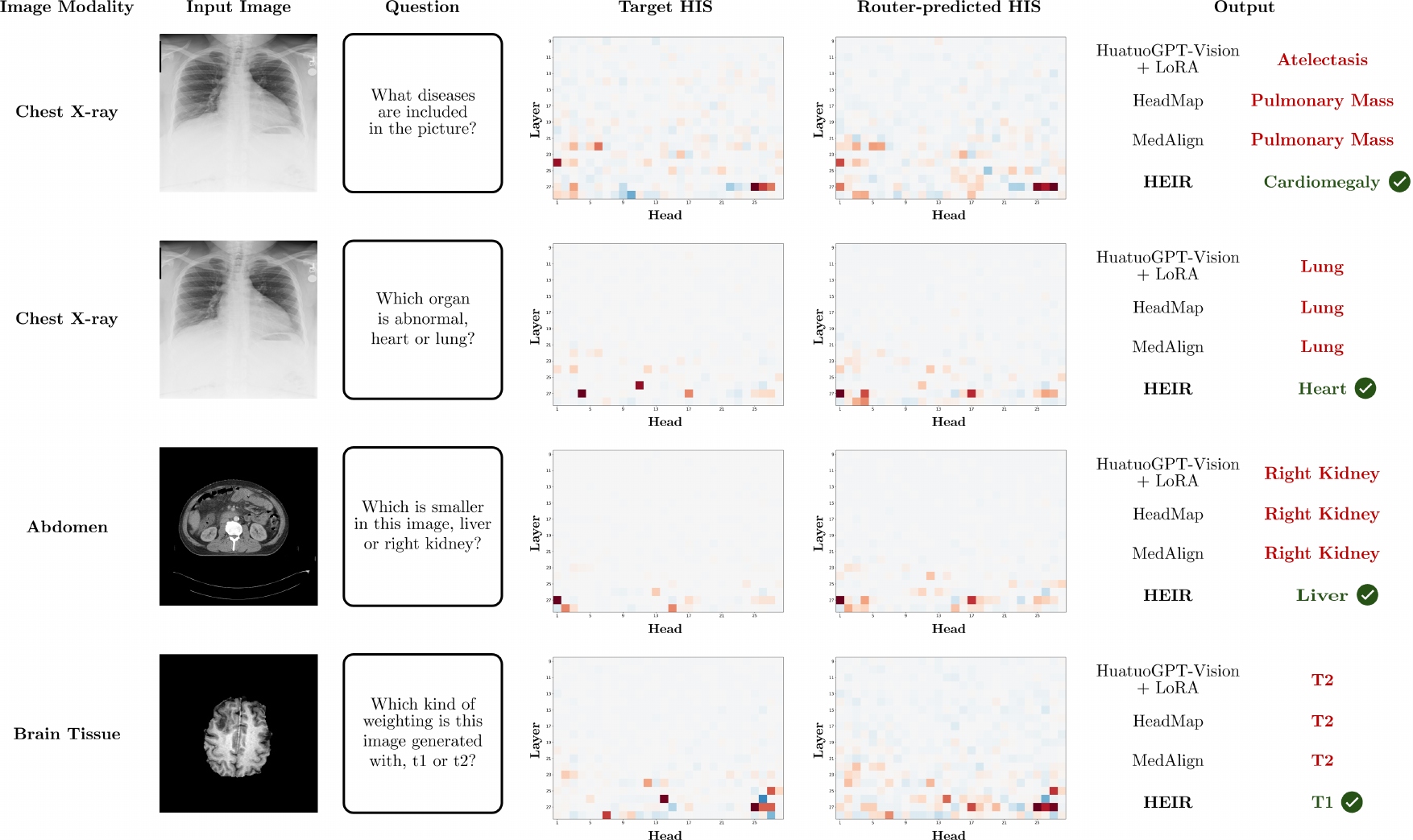}
\caption{Qualitative comparison with HuatuoGPT-Vision-7B on SLAKE. For each input, the heatmaps show the HIS and the router prediction over the routed heads, arranged by layer and head. Cell colors denote the score values (red: high, blue: low).}
\label{fig:qualitative4}
\end{figure*}

\paragraph{Ablation Study on the Training Schedule.}
To verify that each of the three training stages is necessary, we compare training with all three stages against the variants that each remove one stage.
In the variant without the joint stage, the gate never intervenes during training and is applied only at inference. 
As shown in Table~\ref{tab:ablation_schedule}, training with all three stages achieves the best performance on both question types. 
Removing the adaptation or the router alignment stage degrades performance, as the gate intervenes in the backbone before it adapts to the task or before the router is aligned with HIS.
Removing the joint stage also degrades performance, showing the effectiveness of training the router jointly with the backbone through the gate.
These results show that all three stages are necessary for the gate to intervene effectively.

\begin{table}[t]
\centering
\begin{tabular}{l|cc}
\toprule
Training Schedule & Open & Close \\
\midrule
w/o Adaptation       & 86.32 & 91.55 \\
w/o Router Alignment & 86.22 & 91.55 \\
w/o Joint            & 86.79 & 91.55 \\
HEIR             & \textbf{87.14} & \textbf{92.39} \\
\bottomrule
\end{tabular}
\caption{Ablation study on the training schedule with HuatuoGPT-Vision-7B on SLAKE.}
\label{tab:ablation_schedule}
\end{table}
\paragraph{Qualitative Analysis.}
To examine how the proposed method utilizes the heads for each input, we compare the HIS and the router prediction at the first answer-token position on four cases in Figure~\ref{fig:qualitative4}.
The two chest X-ray cases present the same image with different questions.
The heads with high HIS differ between the two questions, indicating that the important heads are determined not by the image alone but also by the question.
On both questions, the baselines produce an incorrect answer pointing to the lung, whereas the proposed method generates the correct answer pointing to the heart by amplifying the heads that the router predicts to be important for each question.
The abdomen and brain tissue cases differ from the chest X-ray cases in both the organ and the question type, and the heads with high HIS differ accordingly, showing that the important heads also vary.
In the brain tissue case, the heads with low HIS stand out, indicating that suppression as well as amplification is required differently across inputs.
Across the four cases, the router prediction follows a pattern similar to HIS, and only the proposed method generates the correct answers to all the questions.
These qualitative results confirm that the proposed method identifies the heads important for each input and modulates them accordingly.

\section{Conclusion}
In this work, we propose a fine-tuning method that guides a Med-LVLM to utilize the attention heads important for generating the answer for each input.
Our proposed Head Importance Score (HIS) directly quantifies each head's input-specific importance for answer generation, and the Head Gate Router trained with HIS as the training signal modulates the output of each head, thereby guiding the Med-LVLM to leverage the knowledge each input requires when generating answers.
Experiments on two Med-LVLM backbones and three Medical VQA benchmarks show that our method outperforms strong baselines in most evaluation settings.

\section*{Acknowledgments}
This work was supported by the Institute of Information \& Communications Technology Planning \& Evaluation (IITP) grant funded by the Korea government (MSIT) (No. RS-2026-25616313; No. RS-2024-00439264; No. RS-2025-02219277, AI Star Fellowship Support (DGIST)), the National Research Foundation of Korea (NRF) grant funded by the Korea government (MSIT) (No. RS-2025-00516124; No. RS-2026-25611334; No. RS-2026-25521905, Bio\&Medical Technology Development Program), and the Ministry of Science and ICT (No. 2026010344, DGIST Start-up Fund Program; No. 26-InnoCORE-08, InnoCORE Program).

\bibliography{references}

\end{document}